\documentclass{article}
\usepackage[preprint]{neurips_2025}
\setcitestyle{authoryear,round,citesep={;},aysep={,},yysep={;}}

\usepackage{amsmath,amssymb, array}
\usepackage{tikz}
\usetikzlibrary{arrows.meta}
\usepackage{booktabs}
\usepackage{graphicx}
\usepackage{tabularx}
\usepackage{multirow}
\usepackage[dvipsnames]{xcolor}
\usepackage{hyperref}
\usepackage{xurl}
\usepackage[T1]{fontenc}
\usepackage{tikz}
\usepackage[utf8]{inputenc}
\definecolor{headerblue}{RGB}{232,240,254}
\definecolor{lightgray}{RGB}{247,248,250}
\newcolumntype{Y}{>{\raggedright\arraybackslash}X}
\newcommand{\code}[1]{\texttt{#1}}

\title{Convention Consistency Matters: Reliable Answer Selection in Financial Document Question Answering\thanks{We thank Ali Shazal for his helpful guidance and feedback throughout this project.}}

\author{
Yuwei Cheng\textsuperscript{\textdagger}
\And
Qiyuan Liu\textsuperscript{\textdagger}
}
\date{}
\hypersetup{
  colorlinks=true,
  citecolor=ForestGreen,
  linkcolor=black,
  urlcolor=black,
  pdfborder={0 0 0},
  pdfauthor={Yuwei Cheng and Qiyuan Liu}
}

\begin{document}
\maketitle
\setcounter{footnote}{0}
\begingroup
\renewcommand{\thefootnote}{\fnsymbol{footnote}}
\footnotetext[2]{\hangindent=1.8em\hangafter=1
Authors listed in alphabetical order. Equal contribution. Department of Statistics, University of Chicago.\\
\texttt{yuweicheng@uchicago.edu}, \texttt{qiyuanliu@uchicago.edu}. }
\endgroup

\begin{abstract}
Question answering over financial documents requires accurate evidence retrieval, numerical computation, and consistent interpretation of reporting conventions. Reporting conventions determine which source editions, reporting periods, data entries, and calculation methods are used to get an answer. We study convention consistency in multi-document financial reasoning, developing a hierarchical agent harness on the public OfficeQA development set that combines parallel retrieval, code-based computation, explicit convention policies, and candidate-answer arbitration. We competed in the OfficeQA Pro v2 live competition on a held-out set with Claude Opus 4.8 as the shared model; evaluated blind in real time, our harness achieved 51.1\% accuracy, versus 32.2\% for Claude Code and 34.4\% for Databricks Genie. Trace analysis shows that our agent can retrieve relevant evidence and compute correctly yet select conventions inconsistent with reference answers, sometimes rejecting the reference-aligned candidate; ablations further show that a larger time budget improves completion without eliminating these mismatches. Moreover, auditing the public OfficeQA development set reveals convention inconsistencies in multiple reference answers, showing that reference-answer consistency matters alongside agent design, a pattern further reflected in the benchmark maintainers' subsequent version 2.1 revision of 18 of the 90 competition questions. Together, these findings underscore the need for both convention-consistent evaluation and auditable, convention-aware agent design. Our code is available at {\small\url{https://github.com/yuwei-cheng/agent_design}}.
\end{abstract}
\section{Introduction}
Financial archives contain the evidence needed to answer questions about receipts, expenditures, and other historical accounts, but assembling an answer requires several kinds of work. A question about a total, ratio, or trend may involve locating tables across volumes, selecting the relevant rows, combining values across reporting periods, and applying a calculation. Two features make this process especially demanding. Later volumes may revise earlier figures, so the system must track which edition it uses and decide whether an original or revised printing governs. Questions may also leave accounting choices unstated, such as which accounts belong in a total, which formula variant applies, or how missing entries should be treated. Together, these choices define the reporting conventions behind an answer, and they can change the final number even when the retrieved values and arithmetic are right.

Language-model agents provide a way to coordinate this work through tools. An agent can search for documents, inspect relevant pages, and execute a program to calculate an answer from the retrieved values \citep{react,pal}. It must also decide what to search for, which tasks to delegate, how to combine evidence, and when to stop gathering information. An agent harness provides the instructions, tools, and runtime controls that organize this process around the model. In our system, an orchestrator plans the work, document and web workers gather evidence, and Python code performs extraction and calculation. Explicit convention policies and candidate-answer arbitration guide choices about data versions, accounting scope, formulas, and output formats, while runtime controls pace execution and reserve time for submission.

We study convention consistency on OfficeQA Pro v2 \citep{officeqa_pro_v2}, which contains 90 questions grounded in 1,435 PDFs and roughly 120,000 pages of U.S.\ Federal Accounts of Receipts and Expenditures from 1793--2024, with questions referencing a median of 5.5 documents and as many as 24. We developed our harness on the 133-question public OfficeQA development set \citep{officeqa} and evaluated it blind in the live OfficeQA Pro v2 competition. The competition released 15 questions at a time with 15 minutes per round, and our system attempted all 15 questions in parallel. Each submission had to match a single reference answer with zero numerical tolerance. In live evaluation with Claude Opus 4.8 as the shared model, our harness answered 51.1\% of questions correctly, answered 31.1\% incorrectly, and left 17.8\% unanswered. The official OfficeQA Pro v2 report lists 32.2\% for Claude Opus 4.8 with Claude Code and 34.4\% for the same model in the Databricks Genie harness \citep{officeqav2}. In a post-competition rerun with three times the time budget, the submission rate increased from 82.2\% to 98.9\% and overall accuracy rose from 51.1\% to 57.8\%.

Analyzing the execution traces shows that once retrieval is parallelized and math is delegated to code, convention consistency becomes the central bottleneck. Nearly 40\% of our live wrong answers (11 of 28) occurred after the agent retrieved the right evidence and computed accurately, including four cases where it computed the exact reference answer and then rejected it in favor of another convention. Giving the agent three times as much time let it finish almost every question, yet accuracy on the 74 questions already answered in the live run did not improve. Auditing the 133-question public OfficeQA development set revealed the other side of the problem, turning up 30 reference answers with clear ground-truth errors or inconsistent conventions across editions, table scope, formulas, and output scale. Subsequent maintenance of OfficeQA Pro v2 reinforces this point. In December 2026, the benchmark maintainers released version 2.1 after auditing 20 flagged competition questions and revised 18 of the 90 items, including 11 ground-truth updates and 7 wording clarifications. Together, these findings show that reliable financial document QA depends on both sides of evaluation. Agents need structured candidate tracking and training on the accounting logic behind unspoken conventions, and benchmarks need consistent, verified reference answers so scores reflect genuine reasoning errors rather than arbitrary convention differences.

\section{Related Work}
\paragraph{Agent Planning and Tool Use.}
A growing body of work investigates how language model agents
coordinate reasoning, planning, and tool execution. ReAct interleaves reasoning with actions so that new observations can guide subsequent steps \citep{react}, while PAL executes generated programs in an interpreter for numerical reasoning \citep{pal}. Magentic-One uses an orchestrator to coordinate specialists in browsing, file access, and coding, and tracks progress to decide when to replan \citep{fourney2024magentic}. LLMCompiler builds a graph of tool dependencies and runs ready calls in parallel \citep{kim2023llm}. MACT pairs planning and coding agents with external tools for complex table question answering \citep{zhou2025efficient}. Our system uses a similar division of responsibilities for question planning, document retrieval, and calculation.

\paragraph{Document Retrieval and Financial Reasoning.} Document-grounded question answering requires agents to integrate
evidence retrieval with numerical reasoning across heterogeneous
sources. PDFTriage retrieves content through document structure \citep{saad2024pdftriage}, while DocAgent combines outline-guided reading with a reviewer that checks complementary evidence \citep{sun2025docagent}. MimirRAG separates query planning, retrieval with metadata filters, evidence validation, and answer generation, and equips its writer with a calculator \citep{samuelsen2026mimirrag}. FinLongDocAgent uses evaluator feedback on missing components and account selection to guide further retrieval \citep{wang2026document}. MoCA-Agent checks claims about facts, formulas, and units before generating and verifying Python programs \citep{abdallah2026moca}. Our analysis focuses on historical Treasury records, where revised figures and implicit accounting conventions complicate the choice of evidence and calculation even after relevant documents have been found.

\paragraph{Agent Adaptation through Feedback.} Agents can also improve their written instructions from experience. ExpeL extracts reusable lessons from successful and failed trajectories \citep{zhao2024expel}. ACE separates generation, reflection, and curation to maintain an evolving playbook \citep{zhang2026agentic}, while GEPA uses execution feedback to propose and evaluate prompt revisions \citep{agrawal2026gepa}. These approaches adapt prompts or context without changing model weights. Our development procedure similarly assigns separate roles to find counterexamples, check their supporting evidence, and decide whether a proposed financial reasoning rule should be kept or revised. Because written prompt rules can still overfit the development set, another line of work updates model weights directly by training financial models on verified Chain-of-Thought reasoning traces \citep{qian2025fino1} and scoring intermediate steps with financial process reward models \citep{zhu2025finprm}.

\paragraph{Budget Management and Failure Analysis.} Resource constraints introduce additional challenges for the
design and evaluation of agent systems. \citet{liu2025budget} expose the remaining tool-call budget and use structured plans to decide whether to pursue a lead or change direction. \citet{wang2026clock} address wall-clock limits by providing remaining-time feedback and restricting command timeouts. Timely Machine trains agents to adapt reasoning and tool use to wall-clock budgets \citep{ma2026timely}. Our harness implements time control through reminders and execution limits. \citet{cemri2026multi} group failures of multi-agent systems into system design, coordination, and verification problems. We examine these concerns in a live setting with 15 minutes to attempt 15 questions in parallel, separating failures caused by time pressure from convention mismatches that persist even with a larger time budget.

\paragraph{Reporting Conventions and Benchmark Reliability.} Ambiguity in financial document question answering often arises
from implicit reporting conventions that admit multiple plausible
interpretations of the same question. Our work connects to research on query ambiguity and benchmark reliability. In financial document QA, \citet{rook2026characterizing} found that 77\% of sampled MultiHiertt questions exhibit ambiguity, with over half rooted in the underlying documents, and \citet{wang2026fininteract} showed that evaluating ambiguous financial questions against a single gold answer creates a single-gold illusion that hides whether an agent resolved the intended accounting convention. In open-domain and multi-hop QA, \citet{lee2025verdict} keep multiple verified interpretations open during retrieval, while \citet{zhang2025a2search} found that 27.6\% of MuSiQue questions admit more than one evidence-backed answer despite listing only one reference key. Broader benchmark audits raise a related concern on the evaluation side. \citet{vendrow2025platinum} documented pervasive label errors and ambiguous questions across 15 popular LLM benchmarks, and \citet{zhu2025abc} showed that unverified ground truth and flawed scoring rules can distort agentic benchmark scores substantially. We bring these two lines of work together on historical Treasury archives, tracing convention mismatches inside a live multi-document agent while auditing convention consistency in the public development set itself.
\section{Agent Harness Design and Development}
\subsection{Development and Evaluation Settings}\label{sec:setting}
We developed and evaluated our agent harness in two settings: offline development and live competition. In the offline development setting, we used the 133 hard questions from OfficeQA \citep{officeqa}, drawn from U.S. Treasury Bulletins (1939--2025) and released with reference answers, to iteratively refine and benchmark our harness. In the live competition setting, our finalized harness was evaluated blind on 90 previously unseen questions from OfficeQA Pro v2 \citep{officeqa_pro_v2}, drawn from a distinct document collection, which is the U.S. Federal Accounts of Receipts and Expenditures (1793--2024), under strict time, formatting, and feedback constraints.

Specifically, the live competition ran across 6 rounds of 15 questions each. Within each round, all 15 questions were released simultaneously and attempted in parallel within a 15-minute time limit. Expected answers were short strings---a number, date, name, or list such as \code{[Massachusetts, 0.866]} (see Appendix~\ref{app:examples} for representative examples). They were scored by exact match against the reference answer (the \emph{key}) with no numerical tolerance; empty responses, wrong values, one-cent differences, or representation mismatches (e.g., reporting \code{0.866} when the key is \code{86.6\%}) all received zero credit. After each submission, the grader returned only binary correctness feedback without revealing the key. Across all 90 questions, teams were allotted at most 3 resubmissions in total to revise incorrect answers before each round's deadline. Under this protocol, success requires not only accurate evidence retrieval and numerical computation, but also alignment with the reporting conventions underlying the reference answer.

\subsection{Harness Architecture}
\begin{figure}[t]
\centering
\includegraphics[width=\textwidth]{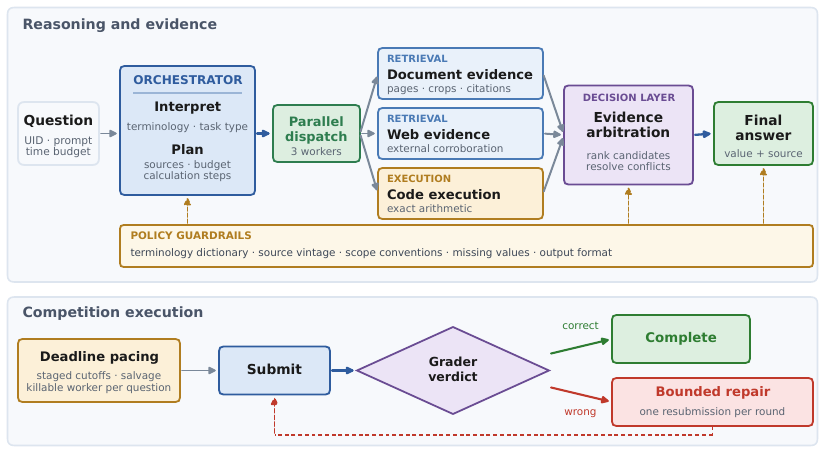}
\caption{The deployed harness. The orchestrator interprets the question and writes a plan; document and web workers gather evidence in parallel; code execution performs extraction and arithmetic; and the rule layer ranks the resulting candidates and emits exactly one. Boxes correspond to the layers of Table~\ref{tab:harness-layers}.}
\label{fig:architecture}
\end{figure}

The final system follows a hierarchical orchestrator--worker architecture (Figure~\ref{fig:architecture}), combining parallel evidence retrieval, code-based computation, and convention-aware candidate arbitration. Table~\ref{tab:harness-layers} summarizes its functional layers and their relationship to convention-sensitive answer selection. Rather than reading raw PDFs, the harness ingested the pre-parsed pages provided by OfficeQA Pro v2, extracted using Databricks' \code{ai\_parse\_document} to preserve text and table structure. The orchestrator interpreted each question, planned retrieval and computation, delegated evidence gathering, and selected the final answer. Document workers located evidence in the Treasury corpus, while web workers resolved external references. Python handled value extraction and deterministic numerical computation, and written convention policies guided how retrieved evidence was interpreted and how candidate answers were compared. A separate runner enforced the shared round deadline and isolated each question in a killable process.

\begin{table}[t]
\caption{Functional layers of the harness and their relationship to convention-sensitive answer selection.}
\label{tab:harness-layers}
\centering
\small
\begin{tabularx}{\textwidth}{@{}l Y Y@{}}
\toprule
\textbf{Layer} & \textbf{Mechanism} & \textbf{Role} \\
\midrule
Interpretation & Terminology lookup and written plan & Identifies the requested quantity, plausible conventions, required sources, calculation steps. \\
Retrieval & Parallel document and web search workers & Locates evidence and its reporting context, including relevant tables, editions, and periods. \\
Execution & Python-mediated extraction and calculation & Computes candidate values under selected inputs and assumptions; arithmetic alone cannot validate the convention. \\
Rule layer & Written rules for choosing between candidates & Guides source-vintage, formula, row-scope, missing-value, and output-scale choices when selecting a final answer. \\
Runtime control & Deadline reminders and output recovery & Limits further retrieval and reserves time for answer selection, submission, and repair. \\
\bottomrule
\end{tabularx}
\end{table}

\begin{figure}[tb]
\centering
\includegraphics[width=\textwidth]{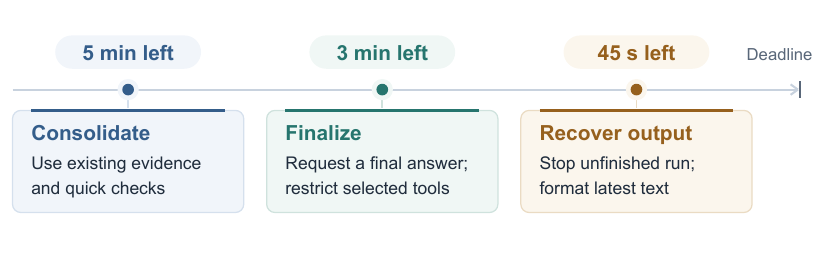}
\caption{Deadline controls for an unfinished question.}
\label{fig:deadline-controls}
\end{figure}

\paragraph{Runtime and deadline controls.} To manage the shared 15-minute round deadline, the runtime control layer issued staged reminders prompting unfinished agents to consolidate evidence and emit a final answer (Figure~\ref{fig:deadline-controls}). New workers received shorter time budgets as the deadline approached; tasks with insufficient remaining time were skipped, and timed-out workers returned partial findings when available. About 45 seconds before the deadline, the runner halted unfinished agents and attempted to format their latest output, while completed answers were submitted immediately (full tool, rule, and runtime details in Appendix~\ref{app:harness-spec}).

\paragraph{Convention policies and candidate arbitration.} We use the term \emph{convention} for a choice that governs how source evidence becomes an answer: which edition supplies a value, which reporting periods are aligned, which rows are included, how missing entries are treated, which formula variant is applied, and how the result is expressed. Some conventions are fixed by the question; others must be inferred from its wording and the documents. Even when evidence retrieval and arithmetic are completely accurate, different conventions can yield different answers.

The harness addresses these choices at two stages. During planning, terminology-triggered instructions and written convention policies surface plausible interpretations, required sources, and calculation steps. During final-answer selection, candidate arbitration compares competing candidates and selects one for submission, instructing the agent to weigh relevant alternatives rather than treat any policy default as conclusive. Because these policies are implemented as prompt-based guidance rather than structural constraints, they do not guarantee that every alternative is explored, preserved, or logged consistently. Our subsequent trace analysis in Section~\ref{sec:results} therefore examines how the agent actually applied them in practice, including cases where a computed candidate was discarded.

\subsection{Harness Development and Live Adaptation}\label{sec:devproc}
During development, we iteratively refined three parts of the harness within its global system prompt and terminology dictionary. \emph{Skills} governed how the agent worked, looking up terminology, writing a plan, delegating searches, and computing in Python. \emph{Convention policies} governed how retrieved evidence was interpreted, including source vintage, reporting period, row scope, missing values, and output scale. \emph{Arbitration rules} governed how the agent chose among competing candidates when those interpretations disagreed. Better skills make retrieval and math more reliable, whereas convention policies and arbitration rules decide which interpretation becomes the final answer. Tuning those rules safely, however, proved much harder.

\begin{figure}[t]
\centering
\includegraphics[width=\textwidth]{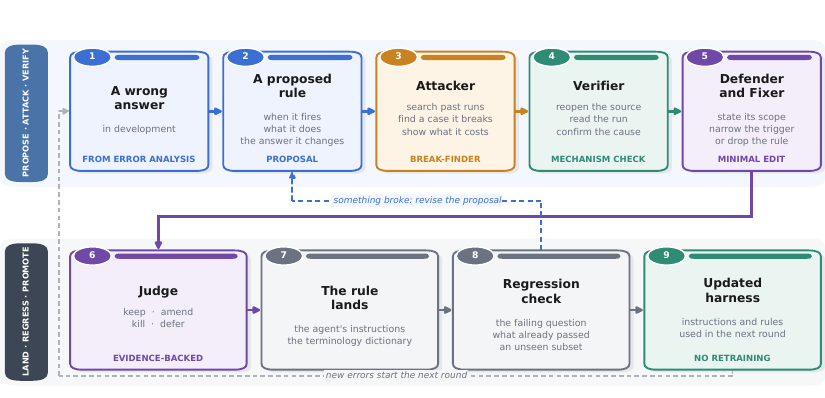}
\caption{Procedure for revising a rule. Above: a failure found in error analysis motivates a proposed rule, which the attacker tries to break, the verifier traces to its cause, and the defender and fixer narrow to what it was meant to cover. Below: the judge rules on it, a kept rule lands in the agent's written instructions, and a regression check re-runs the failing question, the questions that already passed, and an unseen subset. A rule that breaks something goes back as a new proposal. Nothing is retrained.}
\label{fig:devproc}
\end{figure}

\paragraph{Adversarial rule landing.}
A skill fix for retrieval or math rarely hurts other questions, whereas a convention or arbitration rule written too broadly can fix one case while breaking others. We therefore grouped recurring development failures and vetted each proposed rule through an attack-and-verify loop before landing it (Figure~\ref{fig:devproc}; Appendix~\ref{app:dev-details}). Each proposal specified when the rule should trigger, what decision it should change, and which development questions it would affect. An \emph{attacker} searched prior traces for questions the rule would break; a \emph{verifier} checked source pages and traces to confirm the rule itself caused the flip; a \emph{defender} and \emph{fixer} narrowed any overreach or added exceptions; and a \emph{judge} decided whether to land, amend, kill, or defer it.

Only rules that passed source verification and caused no regressions were materialized into the system prompt or terminology dictionary, keeping every change readable and reversible. In practice, this gate screened out unsupported additions and trimmed over-broad clauses. Most landed rules entered with narrower triggers or explicit exceptions, while several proposals were dropped or deferred (details in Appendix~\ref{app:dev-details}). After each batch of edits, we reran affected questions and evaluated an unseen 30-question development subset across repeated runs to monitor accuracy and variance. Across development rounds, our best configuration reached 103/133 (77.4\%) on the Treasury Bulletin development set.

\paragraph{Adaptation to the live competition.}
Offline development and the live competition used two very different document collections. Development questions came from monthly and quarterly Treasury Bulletins (1939--2025), where revisions to a year's figures appear in later issues of that year or early the next. OfficeQA Pro~v2 instead draws on U.S.\ Federal Accounts of Receipts and Expenditures (1793--2024)---a mix of early receipts records, annual Combined Statements of Receipts, Outlays, and Balances, and newer volumes split into separate section files. We kept the same harness architecture, but adapted how it searched, chose versions, and handled the live clock (Appendix~\ref{app:dev-details}). Instead of searching across bulletin issues by keyword, document workers targeted the relevant fiscal-year volumes and section files and checked the following year's volume for prior-year revisions. Our source-vintage rule changed accordingly to prefer the latest printing found, including revised prior-year columns and later reprints. Finally, to fit the timed competition, we ran each question in a killable process that stopped new searches before the deadline, salvaged the best answer in hand, returned bare answer values, and used immediate grader feedback for bounded repair.

\subsection{A Worked Example}\label{sec:worked-example}
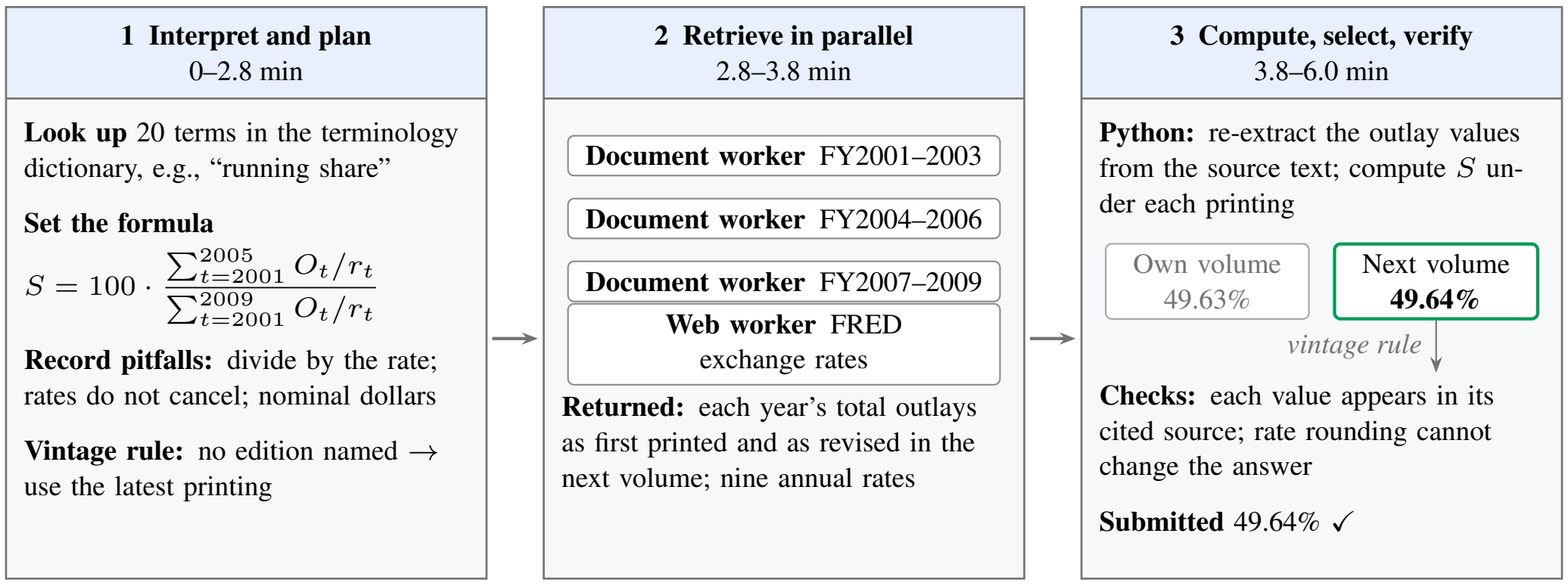
\begin{figure}[t]
\centering
\begin{tikzpicture}[
    font=\scriptsize,
    >={Stealth[length=4pt]},
    frame/.style={draw=black!55, line width=0.5pt},
    note/.style={anchor=north west, text width=3.9cm, align=left, inner sep=0pt},
    worker/.style={draw=black!45, fill=white, rounded corners=1.5pt, inner sep=2.5pt,
                   text width=3.6cm, align=center},
    cand/.style={fill=white, rounded corners=1.5pt, inner sep=2.5pt,
                 text width=1.6cm, align=center},
]
\foreach \x in {0, 4.7, 9.4} {
    \fill[headerblue] (\x,0) rectangle ++(4.2,0.8);
    \fill[lightgray] (\x,-4.2) rectangle ++(4.2,4.2);
    \draw[frame] (\x,-4.2) rectangle ++(4.2,5.0);
    \draw[frame] (\x,0) -- ++(4.2,0);
}
\node[align=center] at (2.1,0.4)  {\textbf{1\enspace Interpret and plan}\\ 0--2.8 min};
\node[align=center] at (6.8,0.4)  {\textbf{2\enspace Retrieve in parallel}\\ 2.8--3.8 min};
\node[align=center] at (11.5,0.4) {\textbf{3\enspace Compute, select, verify}\\ 3.8--6.0 min};
\draw[->, thick, black!55] (4.25,-2.1) -- (4.65,-2.1);
\draw[->, thick, black!55] (8.95,-2.1) -- (9.35,-2.1);

\node[note] at (0.15,-0.2) {%
    \textbf{Look up} 20 terms in the terminology dictionary, e.g., ``running share''\\[5pt]
    \textbf{Set the formula}\\[3pt]
    $\displaystyle S = 100\cdot\frac{\sum\nolimits_{t=2001}^{2005} O_t/r_t}{\sum\nolimits_{t=2001}^{2009} O_t/r_t}$\\[5pt]
    \textbf{Record pitfalls:} divide by the rate; rates do not cancel; nominal dollars\\[5pt]
    \textbf{Vintage rule:} no edition named $\rightarrow$ use the latest printing};

\node[worker] at (6.8,-0.5)  {\textbf{Document worker}\enspace FY2001--2003};
\node[worker] at (6.8,-1.05) {\textbf{Document worker}\enspace FY2004--2006};
\node[worker] at (6.8,-1.6)  {\textbf{Document worker}\enspace FY2007--2009};
\node[worker] at (6.8,-2.15) {\textbf{Web worker}\enspace FRED exchange rates};
\node[note] at (4.85,-2.6) {%
    \textbf{Returned:} each year's total outlays as first printed and as revised in the next volume; nine annual rates};

\node[note] at (9.55,-0.2) {%
    \textbf{Python:} re-extract the outlay values from the source text; compute $S$ under each printing};
\node[cand, draw=black!35, text=black!55] at (10.5,-1.6) {Own volume\\ 49.63\%};
\node[cand, draw=ForestGreen, line width=0.8pt] (latest) at (12.5,-1.6) {Next volume\\ \textbf{49.64\%}};
\draw[->, black!55] (latest.south) -- node[left, font=\scriptsize\itshape] {vintage rule} (12.5,-2.4);
\node[note] at (9.55,-2.5) {%
    \textbf{Checks:} each value appears in its cited source; rate rounding cannot change the answer\\[5pt]
    \textbf{Submitted} 49.64\% $\checkmark$};
\end{tikzpicture}
\caption{How the harness answered Question~48. The orchestrator planned the calculation, ran three document workers and a web worker in parallel, computed $S$ in Python under both printings of the outlay data, and kept the latest printing under the source-vintage policy. Times are minutes after the question was released.}
\label{fig:worked-example}
\end{figure}

To illustrate how the deployed harness resolves convention-sensitive questions in practice, Figure~\ref{fig:worked-example} traces Question~48 (Round~4), which the system answered correctly. The question asks what share of federal outlays over FY2001--2009, converted to pounds at each year's average exchange rate, had been spent by the end of FY2005, reported as a percentage to two decimals. Answering it requires nine outlay totals from the corpus, nine exchange rates from outside it, and a choice of which printing of each total to use.

\paragraph{Planning.}
The orchestrator first looked up the question's terms in the terminology dictionary and wrote a plan that fixed the calculation
\begin{equation}\label{eq:worked-share}
S = 100 \times \frac{\sum_{t=2001}^{2005} O_t/r_t}{\sum_{t=2001}^{2009} O_t/r_t},
\end{equation}
where $O_t$ is total outlays in fiscal year $t$, in millions of dollars, and $r_t$ is that year's average exchange rate in dollars per pound. The plan also recorded likely errors, such as multiplying by the rate or adjusting for inflation, and applied the source-vintage rule: because the question names no edition, use the latest printing of each value.

\paragraph{Retrieval.}
The orchestrator then dispatched four workers in parallel. Three document workers each searched the annual volumes for three fiscal years and returned the ``Total outlays'' line of the \emph{Outlays by Function} table. Because this table also reprints the previous year, each fiscal year has two printings: the original in its own volume and a revised figure in the next volume (Table~\ref{tab:worked-example}). A web worker retrieved the annual exchange rates from the Federal Reserve's FRED database. All four workers finished within about a minute.

\paragraph{Computation and candidate arbitration.}
Instead of copying the workers' reports, the orchestrator re-extracted the values from the source text in Python and evaluated Equation~\eqref{eq:worked-share} under both printings. The original figures give 49.63\% and the revised figures 49.64\%: revisions of at most 0.11\% of a year's total are enough to change the rounded answer. The arbitration step applied the vintage rule and selected 49.64\%. Before answering, the agent checked in code that every outlay figure it used appears in its cited source and that rounding of the exchange rates could not change the result. It submitted 49.64\% six minutes after the question was released, nine minutes before the round deadline, and the answer matched the key.

Both candidates came from correct evidence and the same formula; only the convention differed. The same latest-printing default produced a reference-inconsistent answer for Question~32 (see Appendix~\ref{app:convention-examples}), although neither question names an edition. When the reference convention is unstated, correct retrieval and arithmetic do not by themselves determine the answer.

\begin{table}[t]
\caption{Evidence for Question~48: total outlays in millions of dollars, as first printed in each fiscal year's own volume and as revised in the next volume, and annual exchange rates from FRED. Evaluating Equation~\eqref{eq:worked-share} with each printing gives one candidate; the submitted answer is in bold.}
\label{tab:worked-example}
\centering
\small
\begin{tabular}{@{}l r r r@{}}
\toprule
\textbf{Fiscal year} & \textbf{Own volume} & \textbf{Next volume} & \textbf{Dollars per pound} \\
\midrule
2001 & 1,863,909 & 1,863,769 & 1.4396 \\
2002 & 2,010,962 & 2,010,871 & 1.5025 \\
2003 & 2,156,906 & 2,159,249 & 1.6347 \\
2004 & 2,292,061 & 2,292,629 & 1.8330 \\
2005 & 2,471,796 & 2,471,647 & 1.8204 \\
2006 & 2,654,878 & 2,654,873 & 1.8434 \\
2007 & 2,730,499 & 2,729,199 & 2.0020 \\
2008 & 2,978,433 & 2,978,440 & 1.8545 \\
2009 & 3,521,699 & 3,520,082 & 1.5661 \\
\midrule
Candidate $S$ & 49.63\% & \textbf{49.64\%} & \\
\bottomrule
\end{tabular}
\end{table}
\section{Results and Analysis} \label{sec:results}
\subsection{Overall Performance} \label{sec:overall-perf}

In the live OfficeQA Pro v2 competition, our harness answered 46 of 90 questions correctly (51.1\%), answered 28 incorrectly (31.1\%), and left 16 unanswered (17.8\%; Table~\ref{tab:round-results}). Under the same shared backend (Claude Opus 4.8), the official benchmark report records 32.2\% for Claude Code and 34.4\% for the Databricks Genie harness~\citep{officeqav2}.

Accuracy declined across successive rounds as the task mix shifted from direct series extraction toward implicit conventions, visual parsing, and multi-dozen-page historical ledgers. Round~1 reached 86.7\% with zero wrong answers, whereas Round~3, which centered on accounting conventions, choice of edition, and forecasting, dropped to 40.0\% with 8 wrong answers, the highest error count of any round. Rounds~5 and~6 each scored 33.3\%, combining convention disputes with time exhaustion on dense historical records.

\begin{table}[t]
\centering
\caption{Live performance on OfficeQA Pro v2 by competition round.}
\label{tab:round-results}
\small
\setlength{\tabcolsep}{2pt} 
\begin{tabularx}{\textwidth}{@{}c c >{\raggedright\arraybackslash}X r r r r@{}}
\toprule
Round & Question & Primary focus & Correct & Wrong & Empty & Acc. \\
\midrule
1 & 1--15  & Long-run receipt-expenditure gaps and payments to individual collectors & 13 & 0 & 2 & 86.7\% \\
2 & 16--30 & Historical net totals and long-series extraction & 9 & 3 & 3 & 60.0\% \\
3 & 31--45 & Accounting conventions, choice of edition, and time-series forecasting & 6 & 8 & 1 & 40.0\% \\
4 & 46--60 & Reading charts and official seals on scanned pages & 8 & 6 & 1 & 53.3\% \\
5 & 61--75 & First World War accounts and narrow historical record sets & 5 & 6 & 4 & 33.3\% \\
6 & 76--90 & Regressions and assembling the full list of who was paid & 5 & 5 & 5 & 33.3\% \\
\midrule
Total & 1--90 & 90 questions & 46 & 28 & 16 & 51.1\% \\
\bottomrule
\end{tabularx}
\end{table}

\subsection{Live Error Analysis}\label{sec:error-analysis}

To diagnose the live failures, we traced each incorrect submission through its execution log and classified its immediate cause (Table~\ref{tab:error-taxonomy}). The failures separate cleanly into three mechanisms, namely convention and answer selection, input evidence errors, and deadline pressure.

\begin{table}[t]
\centering
\caption{Causes of the 28 incorrect live answers from execution-log inspection.}\label{tab:error-taxonomy}
\small
\setlength{\tabcolsep}{4pt}
\begin{tabularx}{\textwidth}{@{} >{\raggedright\arraybackslash}p{4.0cm} r >{\raggedright\arraybackslash}X @{}}
\toprule
Error category & Count & Observed failure \\
\midrule
\multicolumn{3}{@{}l}{\textit{Convention and answer selection (11)}} \\
Formula variant or convention & 7 & The formula, scope, or data convention differed from the reference key. \\
Correct answer computed, then rejected & 4 & A reference-matching candidate was computed and explicitly rejected in the log. \\
\midrule
\multicolumn{3}{@{}l}{\textit{Evidence and extraction (11)}} \\
Wrong rows counted & 5 & The set of accounts, districts, years, or table rows was incorrect. \\
Visual or external & 3 & A chart, official seal, or external tool output was misread. \\
Single wrong value & 2 & One misread entry corrupted an otherwise exact series. \\
Marginal difference & 1 & A small component discrepancy remained unexplained. \\
\midrule
\multicolumn{3}{@{}l}{\textit{Time (6)}} \\
Deadline substitution & 6 & Time pressure forced memory, interpolation, or an unverified estimate. \\
\bottomrule
\end{tabularx}
\end{table}

\paragraph{Convention and answer selection.}
Among all error sources, convention mismatches were the most consequential because they ruined answers whose evidence and arithmetic were already right. 11 of the 28 wrong answers failed at this stage, submitting a result computed under a convention that differed from the key. In 7 of them, the agent committed to that alternative formula or convention and never produced the keyed value; in the other four (Questions~32, 44, 72, and 75), it actually computed the exact keyed value as a candidate and then rejected it in favor of another convention.\footnote{We count a case only when the trace explicitly names the keyed value as a candidate and records its rejection.} 

Looking across these 11 failures, the disagreements fall into three patterns. Some were straightforward harness mistakes, where our written rules ignored a clear cue in the question. For example, the agent reported a ratio as a decimal rather than a percentage even though the requested number of decimal places implied a percentage, and in Question~75 it dropped a line item explicitly named in the question simply because the table placed it under a different section heading. Others came from genuinely ambiguous wording where more than one standard interpretation exists. After fitting a log-linear regression with slope $b$ (Question~60), for example, growth can be reported either as $b$ directly or as the compounded rate $\exp(b) - 1$. Similarly, when a budget item changed names over time (Question~72), one can either keep tracking the renamed successor or match only the literal name given in the question, and in Question~29, an index explicitly called ``unnormalized'' in the question was still divided by the number of observations in the reference key. Finally, some keys themselves departed from common accounting defaults. In Question~32, the agent obtained 90.38 from the year's own volume (matching the first element of the original key) but submitted 90.39 from a later revised edition, applying the same latest-printing rule that got Question~48 right (Section~\ref{sec:worked-example}) even though neither question named an edition. In Question~44, several subdepartment rows appeared with printed dashes and no current-year activity, so the agent excluded them rather than zero-filling them to match the keyed slope of $-0.634188$. In Question~72, it computed the keyed average of $\$294,407.50$ by treating no-entry cells as zero, then discarded that candidate because treating blank entries as zero payments seemed hard to justify  (detailed case studies in Appendix~\ref{app:convention-examples}). Across all 28 wrong answers, 10 fell within 1\% of the key (including three within 0.1\%), often separated only by a small edition or convention choice of this kind, yet exact-match grading gave them zero credit.

\begin{figure}[t]
\centering
\begin{tikzpicture}[font=\scriptsize]
\definecolor{ph-plan}{HTML}{86B6EF}
\definecolor{ph-self}{HTML}{3987E5}
\definecolor{ph-wait}{HTML}{EB6834}
\definecolor{ph-digest}{HTML}{1C5CAB}
\definecolor{ph-code}{HTML}{0D366B}
\definecolor{ph-other}{HTML}{B0AFA9}
\definecolor{ink}{HTML}{0B0B0B}
\definecolor{inkmuted}{HTML}{52514E}
\draw[black!12] (0.000,-1.910) -- (0.000,0.350);
\node[anchor=north, text=inkmuted] at (0.000,-1.910) {0};
\draw[black!12] (2.040,-1.910) -- (2.040,0.350);
\node[anchor=north, text=inkmuted] at (2.040,-1.910) {3};
\draw[black!12] (4.080,-1.910) -- (4.080,0.350);
\node[anchor=north, text=inkmuted] at (4.080,-1.910) {6};
\draw[black!12] (6.120,-1.910) -- (6.120,0.350);
\node[anchor=north, text=inkmuted] at (6.120,-1.910) {9};
\draw[black!12] (8.160,-1.910) -- (8.160,0.350);
\node[anchor=north, text=inkmuted] at (8.160,-1.910) {12};
\draw[black!12] (10.200,-1.910) -- (10.200,0.350);
\node[anchor=north, text=inkmuted] at (10.200,-1.910) {15};
\node[anchor=north, text=inkmuted] at (5.100,-2.230) {Mean minutes per question};
\draw[densely dashed, inkmuted] (10.200,-1.910) -- (10.200,0.400);
\node[anchor=south, text=inkmuted] at (10.200,0.400) {15-min round};
\node[anchor=east, text=ink, align=right] at (-0.15,0.000) {Modern volumes\\[-1pt]{\color{inkmuted}2001--2024, $n=9$}};
\fill[ph-plan] (0.000,-0.230) rectangle (1.404,0.230);
\node[text=ink] at (0.714,0.000) {2.1};
\fill[ph-self] (1.454,-0.230) rectangle (2.379,0.230);
\node[text=white] at (1.917,0.000) {1.4};
\fill[ph-wait] (2.429,-0.230) rectangle (2.931,0.230);
\fill[ph-digest] (2.981,-0.230) rectangle (4.022,0.230);
\node[text=white] at (3.502,0.000) {1.6};
\fill[ph-code] (4.072,-0.230) rectangle (4.740,0.230);
\node[text=white] at (4.406,0.000) {1.1};
\fill[ph-other] (4.790,-0.230) rectangle (4.939,0.230);
\node[anchor=west, text=ink, fill=white, inner sep=1pt] at (5.044,0.000) {\textbf{7.3}};
\node[anchor=east, text=ink, align=right] at (-0.15,-0.780) {Historical statements\\[-1pt]{\color{inkmuted}1875--1994, $n=43$}};
\fill[ph-plan] (0.000,-1.010) rectangle (1.430,-0.550);
\node[text=ink] at (0.727,-0.780) {2.1};
\fill[ph-self] (1.480,-1.010) rectangle (2.416,-0.550);
\node[text=white] at (1.948,-0.780) {1.5};
\fill[ph-wait] (2.466,-1.010) rectangle (3.633,-0.550);
\node[text=white] at (3.049,-0.780) {1.8};
\fill[ph-digest] (3.683,-1.010) rectangle (5.019,-0.550);
\node[text=white] at (4.351,-0.780) {2.0};
\fill[ph-code] (5.069,-1.010) rectangle (7.208,-0.550);
\node[text=white] at (6.139,-0.780) {3.2};
\fill[ph-other] (7.258,-1.010) rectangle (7.451,-0.550);
\node[anchor=west, text=ink, fill=white, inner sep=1pt] at (7.556,-0.780) {\textbf{11.0}};
\node[anchor=east, text=ink, align=right] at (-0.15,-1.560) {Early ledgers\\[-1pt]{\color{inkmuted}1793--1884, $n=38$}};
\fill[ph-plan] (0.000,-1.790) rectangle (1.486,-1.330);
\node[text=ink] at (0.756,-1.560) {2.2};
\fill[ph-self] (1.536,-1.790) rectangle (2.571,-1.330);
\node[text=white] at (2.053,-1.560) {1.6};
\fill[ph-wait] (2.621,-1.790) rectangle (4.157,-1.330);
\node[text=white] at (3.389,-1.560) {2.3};
\fill[ph-digest] (4.207,-1.790) rectangle (5.373,-1.330);
\node[text=white] at (4.790,-1.560) {1.8};
\fill[ph-code] (5.423,-1.790) rectangle (8.043,-1.330);
\node[text=white] at (6.733,-1.560) {3.9};
\fill[ph-other] (8.093,-1.790) rectangle (8.342,-1.330);
\node[anchor=west, text=ink, fill=white, inner sep=1pt] at (8.447,-1.560) {\textbf{12.3}};
\fill[ph-plan] (-2.600,1.230) rectangle (-2.300,1.430);
\node[anchor=west, text=ink] at (-2.240,1.330) {Interpret and plan};
\fill[ph-self] (0.950,1.230) rectangle (1.250,1.430);
\node[anchor=west, text=ink] at (1.310,1.330) {Read documents itself};
\fill[ph-wait] (4.500,1.230) rectangle (4.800,1.430);
\node[anchor=west, text=ink] at (4.860,1.330) {Wait for workers};
\fill[ph-digest] (-2.600,0.870) rectangle (-2.300,1.070);
\node[anchor=west, text=ink] at (-2.240,0.970) {Digest worker reports};
\fill[ph-code] (0.950,0.870) rectangle (1.250,1.070);
\node[anchor=west, text=ink] at (1.310,0.970) {Code iterations and checks};
\fill[ph-other] (4.500,0.870) rectangle (4.800,1.070);
\node[anchor=west, text=ink] at (4.860,0.970) {Start-up and submission};
\end{tikzpicture}
\caption{Mean time per question in each phase, grouped by the documents the question draws on. Blue segments are orchestrator turns, orange is time spent waiting for workers, and gray covers start-up, submission, and one restart after an API error. Accuracy in the three groups was 7/9, 22/43, and 17/38.}
\label{fig:time-breakdown}
\end{figure}
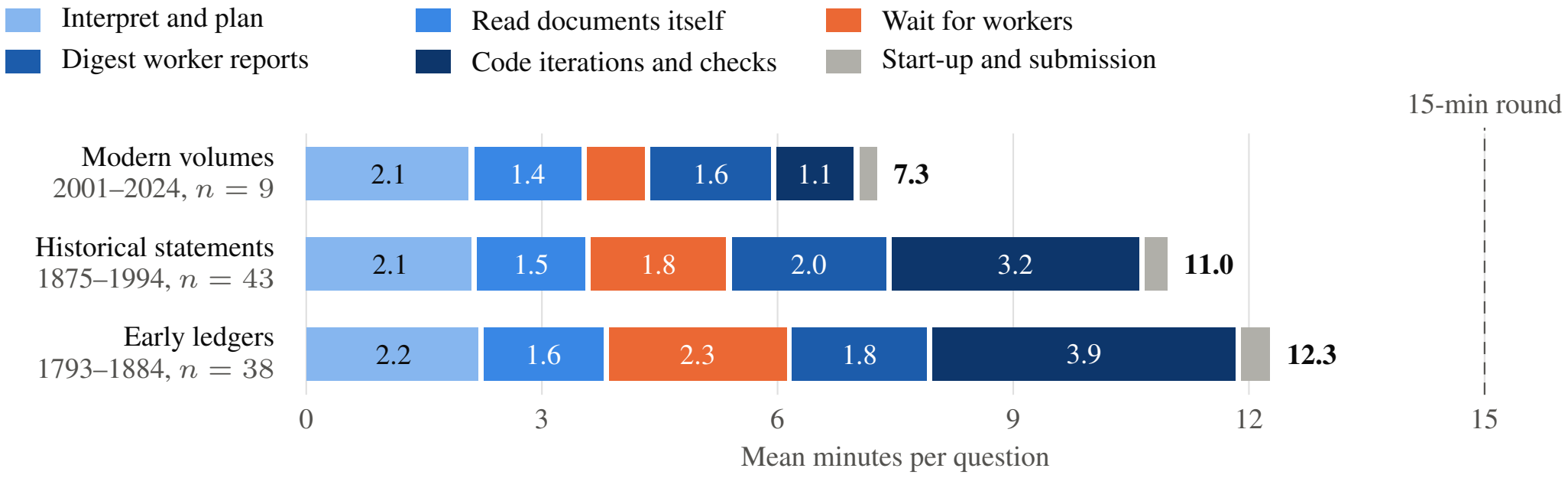

\paragraph{Evidence errors and time limits.} The other 11 wrong answers started from bad inputs rather than wrong conventions, including selecting the wrong set of accounts or rows across multi-page tables, misreading a scanned chart, seal, or external source, or pulling a single wrong value into an otherwise exact series. None of the failures came from Python execution or math itself, even on Gini coefficients, regressions, and forecasts, and once the right values and interpretation reached code, the calculation succeeded. The remaining 22 failures (16 unanswered questions and 6 deadline substitutions) came from running out of time, including cases where a worker missed an existing table and left the orchestrator to interpolate or rely on recall near the deadline. As Figure~\ref{fig:time-breakdown} shows, most of that time went to the orchestrator's own turns rather than waiting on workers. Speed depended on document layout rather than document count. Modern volumes have clean tables and finished quickly, while scanned historical statements and early ledgers took much longer largely because the orchestrator spent repeated coding turns trying to extract numbers from irregular tables.

\subsection{Time Budget and Retries}\label{sec:time-probe}
To test how much of the error came from running out of time rather than choosing the wrong convention, we reran all 90 OfficeQA Pro v2 questions after the competition with three times the per-question time budget.

\paragraph{More time improves completion, not convention consistency.}
Tripling the time budget raised the submission rate from 82.2\% to 98.9\%, cutting unanswered questions from 16 to 1, and eight of those newly completed questions were correct, lifting overall accuracy from 51.1\% to 57.8\%. On the 74 questions that the live system had already answered, however, accuracy did not improve, as correct answers moved from 46 to 44. Across the two runs combined, 60 of 90 questions were answered correctly at least once, meaning the longer run fixed 6 previously wrong answers while flipping 8 previously right answers to wrong. Extra time lets the agent finish slow historical tables, but it does not steer completed answers toward the right convention.

\paragraph{Retries without convention tracking.}
Even with immediate binary feedback during the live competition, re-running a failed question from scratch had limited effect. Because our repair loop did not track or switch specific conventions across attempts, three of the five internal retries reproduced the original answer (without using a resubmission token), and only two yielded a different answer (one correct). Turning negative feedback into a reliable gain requires keeping alternative candidates from the first pass and explicitly testing a different convention on the retry.

\subsection{Convention Inconsistencies and Ground-Truth Errors in the Development Set} \label{sec:dev-audit}

While developing our harness on the 133-question public OfficeQA hard set~\citep{officeqa}, we routinely checked the original Treasury Bulletins and external tables whenever the agent disagreed with the published key. That audit surfaced 30 questions (22.6\%) where the reference answer either contains a clear error or depends on an unstated, inconsistent convention (Table~\ref{tab:gt-audit-summary}; full item-by-item evidence in Appendix~\ref{app:gt-audit}).

\begin{table}[t]
\centering
\caption{Summary of the 30 audited reference-answer issues in the public OfficeQA development hard set.}
\label{tab:gt-audit-summary}
\small
\setlength{\tabcolsep}{3pt}
\begin{tabularx}{\textwidth}{@{} >{\raggedright\arraybackslash}p{2.8cm} r >{\raggedright\arraybackslash}p{2.6cm} >{\raggedright\arraybackslash}X @{}}
\toprule
Audit category & Count & Example UIDs & Core discrepancy \\
\midrule
Ground-truth \& question  defects & 8 & \texttt{UID0013}, \texttt{UID0110}, \texttt{UID0120}, \texttt{UID0154} & Wrong formula, count, or sign; missing space breaking the scorer; or question contradicting the key (net vs.\ gross, CY vs.\ FY, unitless ratio vs.\ billions). \\
\addlinespace[3pt]
Source vintage \& reclassification & 10 & \texttt{UID0039}, \texttt{UID0049}, \texttt{UID0065}, \texttt{UID0073} & Seven keys use first-publication bulletins despite later official revisions; others mix pre-/post-reclassification series (FEMA/DHS, FY1941 Budget) or in-year snapshots. \\
\addlinespace[3pt]
Underspecified conventions & 12 & \texttt{UID0069}, \texttt{UID0130}, \texttt{UID0150}, \texttt{UID0201} & Question omits decisive choices: table family (TSO-1 vs.\ OFS-1), FX-before-smoothing order, 2-value Gini or Fisher Ideal form, FX precision, or decimal vs.\ percent scale. \\
\midrule
Total & 30 & --- & 22.6\% of the 133-question hard development set. \\
\bottomrule
\end{tabularx}
\end{table}

These findings connect directly to what happened in the live competition. Just as several development keys used first-publication bulletins even after official revisions appeared, OfficeQA Pro v2 keyed Question~48 to revised figures and Question~32 to original figures without naming an edition in either question. When reference answers switch between original and revised editions across questions, no fixed default rule in the agent can get both right. Post-competition maintenance of OfficeQA Pro v2 independently confirmed this pattern. In December 2026, Databricks released version 2.1 after auditing 20 flagged competition tasks and revised 18 of the 90 questions, consisting of 11 ground-truth updates and 7 wording clarifications. Notably, version 2.1 updated the official key for Question~32 from 90.38 to 90.39 (matching our live submission based on the revised FY 2003 printing), added an explicit instruction in Question~44 to treat reported rows with no current-year activity as \$0, and clarified the decimal output format in Question~60. More broadly, the unstated choices we found in the development set fall into the same families (table scope, formula definitions, external sources, and output scale) that caused our live errors in Section~\ref{sec:error-analysis}.

This matters for both building and evaluating agents. Offline, refining rules against inconsistent or flawed reference answers risks fitting one-off quirks of the dataset instead of general accounting logic. Online, under zero-tolerance exact-match scoring on a blind test set, reliable ground-truth conventions are just as important as agent design in determining the final score.
\section{Discussion and Conclusion}
\label{sec:discussion}

Our live evaluation and development-set audit point to a single conclusion. Once retrieval is parallelized and arithmetic is delegated to code, the primary bottleneck in financial document QA is \emph{convention consistency} on both the agent side and the benchmark side. Addressing this bottleneck requires changes to how agents are architected and trained, and to how reference answers are constructed and scored.

\subsection{Agent Design and Training for Unspoken Conventions} \label{sec:disc-agent}

\paragraph{Keep competing candidates instead of discarding them.}
Multiple defensible interpretations are common in financial document QA. \citet{rook2026characterizing} found that 77\% of sampled MultiHiertt questions exhibit ambiguity, with over half coming from the documents themselves. Because competing interpretations arise routinely, a harness should not throw them away after choosing one answer. In our current harness, however, candidate comparison is only a prompt instruction, so once the agent outputs a single string, rejected candidates are lost in free-form text. A better design stores extracted facts (numbers and source locations) separately from revisable conventions (edition, row scope, formula, missing-value treatment, and rounding) in a structured candidate list maintained by the harness. Similar to recent disambiguation and verification agents that keep multiple evidence-backed interpretations open before selecting an answer~\citep{lee2025verdict,abdallah2026moca}, written policies should rank this list rather than discard the runners-up. Keeping the assumptions attached to each candidate lets the system or a human reviewer compare two candidates side by side and see which single choice changed the number.

\paragraph{Targeted retries, self-checks, and early baselines.}
Once competing candidates and their assumptions are saved, negative feedback during a round becomes much easier to use. Instead of re-running a failed question from scratch (which rarely changed conventions in Section~\ref{sec:time-probe}), a retry can flip one high-risk assumption and submit the next-ranked candidate already on the list. That directly addresses failures like the four live questions where the agent computed and then rejected the keyed value. Before submitting any candidate, two simple checks can also screen out avoidable mistakes across corpora. The harness should flag any interpretation that leaves an explicit constraint in the question unused, and it should check whether the chosen output scale (such as decimal versus percentage) fits the requested rounding precision. Finally, our live runner only salvaged unfinished questions in the last 45 seconds, which still left 16 questions blank on irregular historical ledgers. Saving a verified provisional answer early before spending extra turns on revisions or fine-grained checks, and pacing time across questions rather than letting slow tables exhaust the clock, follows recent work on budget- and clock-aware agents~\citep{liu2025budget,wang2026clock,ma2026timely}.

\paragraph{Teaching unspoken convention logic via Chain-of-Thought training.}
Even with saved candidates and better runtime control, ranking still depends on how the agent judges unspoken conventions, and static prompt rules do not transfer reliably. Both harness mistakes in Section~\ref{sec:error-analysis} came from rules that passed offline attack-and-verify on the Treasury Bulletin development set yet overrode explicit wording on unseen OfficeQA Pro v2 questions. This mirrors a general limitation of prompt and playbook adaptation methods~\citep{zhao2024expel,zhang2026agentic,agrawal2026gepa}. Going beyond fixed rules requires post-training the agent rather than adding more prompt instructions. In future work, we can train models on domain-verified Chain-of-Thought (CoT) trajectories~\citep{qian2025fino1} that explicitly walk through unspoken accounting logic, such as telling a routine data revision apart from a structural reclassification that breaks time-series comparability, deciding between literal account names and renamed successors, and recognizing when wording in the question overrides a corpus default. We can further pair CoT training with a financial process reward model to score intermediate reasoning steps and rank candidate trajectories~\citep{zhu2025finprm}, and condition the agent on explicit financial ambiguity categories such as entity scope, temporal scope, metric definition, and filing vintage~\citep{wang2026fininteract}.

\subsection{Reliable Benchmarks Matter as Much as Agent Design}
\label{sec:disc-benchmark}

\paragraph{Enforcing convention consistency when constructing ground truth.}
Our audit of 30 questions in the public OfficeQA set shows that benchmark quality matters just as much as agent design. The benchmark maintainers' own version 2.1 revision of 18 of the 90 OfficeQA Pro v2 questions underscores the same point on the held-out competition set. Similar issues have been documented across LLM and agent evaluations more broadly. \citet{vendrow2025platinum} audited 15 popular benchmarks and found that label errors and ambiguous questions often hide real model failures, while \citet{zhu2025abc} showed that unverified ground truth and flawed scoring rules in agentic benchmarks can distort reported scores sharply. The risk is even higher when reference answers for a benchmark or competition are generated or checked by LLM agents \citep{officeqa}. When separate agent runs answer different questions without a shared rulebook, they naturally drift across source editions, external exchange-rate providers, formula variants, and rounding conventions. Building a reliable financial benchmark therefore calls for a written, corpus-wide convention policy before answers are produced, followed by automated checks before keys are locked. Those checks should verify that wording in the question (such as net versus gross, calendar versus fiscal year, units, and rounding precision) matches the source table used for the key, that revised editions are treated the same way across questions, and that formatted strings pass the exact scorer parser, including details like spaces after commas in bracketed lists.

\paragraph{Making unspoken conventions explicit in evaluation.}
Even when individual keys are carefully checked, exact-match scoring with zero numerical tolerance breaks down whenever a question leaves a decisive convention unstated. In our live evaluation, 10 of the 28 incorrect submissions fell within 1\% of the key, including three within 0.1\%, yet received zero credit despite often differing only by a single edition or convention choice. In financial QA, \citet{wang2026fininteract} describe this problem as the single-gold illusion, where grading against one bare answer cannot separate an agent that followed sound accounting logic from one that guessed a default. A similar issue appears in multi-hop QA, where \citet{zhang2025a2search} found that 27.6\% of MuSiQue questions admit more than one evidence-backed answer even though the dataset lists only one gold key. Benchmarks can avoid penalizing valid convention choices in two practical ways. The most direct fix is to state the governing edition, table family, formula variant, external source, and output scale in the question whenever more than one standard interpretation exists. When a benchmark intentionally leaves a convention unstated in the question, the reference answer itself can pair the numeric value with the convention that produced it (such as edition, row scope, formula, and missing-value rule), allowing evaluation to check both the number and its stated assumptions or to accept an audited set of valid answers.

\subsection{Conclusion}\label{sec:conclusion}
Our harness answered 51.1\% of the 90 OfficeQA Pro v2 questions correctly in the live competition and 57.8\% with three times the time budget, with no arithmetic errors once the extracted values reached Python. Reading the execution traces showed that nearly 40\% of the wrong answers came from convention mismatches rather than bad retrieval or math, including four cases where the agent computed the reference answer and then rejected it. Giving the agent more time let it finish almost every question, yet accuracy on already-answered questions did not improve. At the same time, auditing the 133-question public OfficeQA development set turned up 30 reference answers with clear errors or inconsistent conventions across the same categories, including editions, table scope, formulas, and output scale. Making financial document QA reliable will take work on both sides. Agents need to keep competing candidates open and learn the accounting logic behind unspoken conventions, and benchmarks need consistent, verified reference answers so evaluation measures real reasoning errors rather than arbitrary convention differences.
\bibliography{references}
\bibliographystyle{iclr2026ready_conference}
\clearpage
\appendix
\section{Dataset Examples} \label{app:examples}
Table~\ref{tab:examples} shows representative questions from the public OfficeQA development set and the live OfficeQA Pro v2 competition. These examples illustrate why answering requires combining multi-document retrieval, external web lookup, visual chart reading, and programmatic calculation, as well as adhering to strict reporting-period alignment and exact answer formatting across lists, currencies, dates, decimals, and percentages. Long source lists are shortened for readability.

\begin{table}[h]
\caption{Representative competition and development questions.}
\label{tab:examples}
\centering
\scriptsize
\begin{tabularx}{\textwidth}{@{}l l Y l Y@{}}
\toprule
\textbf{Split} & \textbf{Identifier} & \textbf{Question summary} & \textbf{Answer} & \textbf{Evidence and reasoning} \\
\midrule
Competition & 1 & Compare the Gini coefficients of collector payments in Massachusetts and Virginia in 1797. & [Massachusetts, 0.866] & One 1797 receipts file; extract per-collector values and compute two Gini coefficients. \\
Competition & 2 & Build a combined CY 1792--1799 revenue series and compute an exponential moving average with span 5. & \$7,046,001.98 & Fifteen historical receipts files; reconcile years, combine series, and calculate the EMA. \\
Competition & 3 & Compute the average sustainability gap across full reporting periods in the 1840s. & 21.58 & Nine files covering 1840--1849; construct comparable period values and average the derived gaps. \\
Development & D-34 & Find when the third paper listed in the June 1992 Bulletin's Research Paper Series was published by NBER. & August 1986 & June 1992 Treasury Bulletin plus an external NBER record; requires document-to-web entity resolution. \\
Development & D-46 & From a September 1988 Bulletin chart, calculate the share of gross federal obligations that was not service-related. & 69\% & Visual chart reading followed by a complement calculation: 100\% $-$ 31\%. \\
\bottomrule
\end{tabularx}
\end{table}

\section{Extended Harness Specification}\label{app:harness-spec}

\paragraph{Tool surface.}
Each role in Figure~\ref{fig:architecture} had its own set of tools. Document workers focused on corpus retrieval, with tools for listing and searching files, reading pre-parsed pages from \texttt{ai\_parse\_document}, locating specific PDF pages, and rendering or cropping page regions for charts, seals, and irregular scans. Web workers handled external references through web search and page fetching. The orchestrator coordinated both worker types via terminology lookup, plan writing, and parallel subagent dispatch, while also holding direct access to document reading, page cropping, web fetching, and Python execution so it could verify citations and re-extract values itself before computing candidates.

\paragraph{Rule layer.}
The rule layer combined a query-triggered financial terminology dictionary with written convention and arbitration rules stored across the global system prompt and the dictionary (development details in Appendix~\ref{app:dev-details}). Together, these rules covered percent change versus absolute difference, calendar versus fiscal years, population versus sample formulas, annualization, normalization, debt-total selection, choice of edition, missing entries, and answer formatting. They guided the intended workflow of terminology lookup, planning, parallel retrieval, code-based extraction and checking, candidate selection, and submission, operating as prompt-level guidance rather than hard structural constraints.

\paragraph{Runtime controls.}
Runtime controls implemented the staged cutoffs shown in Figure~\ref{fig:deadline-controls}.
As the 15-minute round deadline approached (at 5 minutes and 3 minutes remaining), the runner sent consolidation reminders, shortened timeouts for newly launched workers, and restricted new worker dispatch, custom URL fetching, and PDF rendering so remaining time went to finalizing answers. Workers were instructed to report findings incrementally so partial evidence could still be salvaged if a worker timed out. When unfinished runs were halted 45 seconds before the deadline, the runner took the latest emitted text and allowed up to 20 seconds to format a bare answer for submission. While round time and resubmission tokens remained, the runner could also retry failed submissions or revisit unanswered or wrong attempts within the same shared round clock, overlapping with initial attempts that were still running.

\section{Offline Development and Live Adaptation} \label{app:dev-details}

\subsection{Where Rules Live and Attack-and-Verify Roles}
All rule updates went into two plain-text files without changing model weights. General workflow instructions and global checks, such as comparing candidate answers and checking editions or row scope, were written into the system prompt. More specific domain conventions were stored in the terminology dictionary. Whenever a question contained a matching phrase, the lookup tool pulled the corresponding definition, rule, and exceptions into the orchestrator's working context.

Each proposed rule specified the development failure that motivated it, the trigger condition under which it should activate, and the decision it should change, separating an extraction or arithmetic error from a valid calculation run under a different convention. Five offline roles governed whether a proposal entered the harness. An attacker searched prior development traces for questions where the trigger would fire and overturn a previously correct answer or pull the wrong evidence. A verifier reopened source pages and execution traces to check whether the rule itself could flip the target answer rather than merely offering a post-hoc story. A defender and a fixer narrowed the scope, tightened triggers, added explicit exceptions, or cut clauses that caused regressions. A judge then issued one of four verdicts (land, amend, kill, or defer) recorded in a structured decision log. Accepted edits were written into the system prompt or terminology dictionary as versioned configuration changes, and these roles were only part of offline development rather than extra workers invoked during live runs.

\subsection{Rule Outcomes and Regression Checks}
We tested 12 proposed rules through this loop during development. Nine were added to the harness (two in the system prompt and seven in the terminology dictionary), usually after narrowing when they apply or adding exceptions (Table~\ref{tab:app-interventions}). The other three were not added. One rule for widening multi-period document searches was dropped after checking the traces showed that the agent had already searched outside the main window and stopped early for other reasons, so another prompt rule would not have fixed the answer. Two other proposals (preferring as-reported figures and adding an extra planning check) were set aside because the small potential gain was not worth the risk of breaking other questions or lengthening the prompt.

Even among the nine rules we kept, two had overly broad clauses removed during testing. For the entity-scope rule, testing found a development question where assuming the same set of reporting institutions across different tables gave the wrong answer, so we kept only the narrower check on adjacent table panels. For the exchange-rate rule, counterexamples showed that trying to separate par from market exchange-rate reprints broke valid answers, so we kept only the preference for official exchange-rate sources and fallback handling when a parsed table was corrupted.

\begin{table}[t]
\centering
\small
\setlength{\tabcolsep}{4pt}
\caption{Landed convention and arbitration rules from offline development. ``Prompt'' denotes a global rule in the system prompt, and ``Dictionary'' denotes a query-triggered entry in the terminology dictionary.}
\label{tab:app-interventions}
\begin{tabularx}{\textwidth}{@{} >{\raggedright\arraybackslash}p{3.0cm} l >{\raggedright\arraybackslash}X >{\raggedright\arraybackslash}X @{}}
\toprule
\textbf{Rule} & \textbf{Surface} & \textbf{Decision encoded} & \textbf{Attack-and-verify outcome} \\
\midrule
Entity-scope gating & Prompt & Restrict entity scope using explicit table and sibling-panel cues. & Landed after removing a corpus-false cross-table reporter-universe clause. \\
\addlinespace[2pt]
Fiscal-year consistency & Prompt & Keep fiscal-year definitions consistent across all terms of a multi-document calculation. & Landed as a global planning and validation check. \\
\addlinespace[2pt]
Decimal vs.\ percentage scale & Dictionary & Distinguish decimal ratios from percentages using wording and requested precision. & Landed with exceptions so generic scale defaults do not override explicit cues. \\
\addlinespace[2pt]
Liability table-family selection & Dictionary & Select the liability table family named in the question rather than a nearby aggregate. & Landed as a triggered table-family check. \\
\addlinespace[2pt]
Official exchange-rate source & Dictionary & Prefer a pinned official exchange rate and recover from corrupted parses. & Landed after removing a par-versus-market reprint clause that broke valid answers. \\
\addlinespace[2pt]
Midpoint normalization & Dictionary & Apply midpoint normalization explicitly when a question defines a symmetric change. & Landed with a narrow mathematical trigger. \\
\addlinespace[2pt]
Department-total isolation & Dictionary & Separate a named department total from government-wide or subtotal rows. & Landed as an inclusion-set guard. \\
\addlinespace[2pt]
Inflation base-year binding & Dictionary & Bind inflation adjustments to the base year and series specified in the question. & Landed with source and base-year checks. \\
\addlinespace[2pt]
Month-end observation alignment & Dictionary & Use the requested month-end observation rather than a monthly average or nearby publication date. & Landed as a date-alignment rule. \\
\bottomrule
\end{tabularx}
\end{table}

After each batch of edits, we reran the affected development questions to confirm the target fix and ran an unseen 30-question development subset three times to track accuracy and run-to-run variance. Proposals that failed to flip the motivating case or caused regressions on previously correct items were not promoted. On the full 133-question public OfficeQA development set, the best single-pass configuration (Fable~5 at high reasoning effort) reached 103/133 (77.4\%), and a simulated competition with immediate grader feedback and bounded repair reached 111/133 (83.5\%).

\subsection{Types of Convention Rules}
The rules in our harness cover six common kinds of convention choices. The first is choosing which edition to use when an original report disagrees with a later revised column or reprint, defaulting to the latest printing unless the question names a specific edition. The second is aligning time periods, such as keeping fiscal and calendar years separate and matching exact start dates, end dates, or month-end snapshots. The third is deciding which accounts, departments, or rows belong in a total instead of pulling a nearby subtotal. The fourth is handling missing entries, deciding whether a blank cell or printed dash should be skipped or treated as zero. The fifth is picking between competing formulas built on the same numbers, such as midpoint normalization or reporting a log-linear slope versus compounded growth. The last is matching the exact output scale and format, separating decimals from percentages and absolute differences from percentage-point changes.

\subsection{Adapting from Development to Live Competition}
Offline development used U.S.\ Treasury Bulletins, which were published monthly before 1983 and quarterly afterward. OfficeQA Pro~v2 instead used 1,435 PDFs of annual Combined Statements and early federal receipts records spanning 1793--2024, grouped into four historical collections with modern years split into separate section files. Moving to this new corpus required three main changes beyond the live deadline controls in Appendix~\ref{app:harness-spec}.

First, document search changed from keyword searches across bulletin issues to looking up each fiscal year's volume and section files directly. Workers checked every year in the requested range and also looked at the next year's volume whenever prior-year numbers might have been revised. Second, our edition rule changed to match the new archive. In development, the agent checked later issues from the same year and the March issue of the next year for updates, whereas in the live run it defaulted to the latest printing it could find, including prior-year columns marked with \texttt{r} for revised and later reprints. Third, we updated the system prompt with the new file layout, required workers to report exact sources, enforced bare-value answers with no extra text, passed the orchestrator's plan and remaining time to each worker, and switched the underlying model from Fable~5 (high effort) to Claude Opus~4.8 (maximum effort).

\section{Case Studies of Convention-Sensitive Errors} \label{app:convention-examples}

This appendix walks through the convention-sensitive questions summarized in Section~\ref{sec:error-analysis}. Each case illustrates a concrete point where the agent retrieved valid Treasury records and executed accurate calculations, yet had to choose among competing accounting or statistical conventions.

\paragraph{Source vintage and output scale (Question 32).}
Question 32 asks for the three-firm concentration ratio across nine subcategories of federal budget receipts for FY 2002, FY 2004, FY 2006, and FY 2008, rounded to the hundredths place. During the live run on OfficeQA Pro v2, the system computed $90.38$ from the FY 2002 volume, which matched the first entry of the original key $[90.38, 89.78, 90.91, 91.40]$, but submitted $90.39$ after preferring the revised FY 2002 receipts total of $\$1,853,051$ million printed in the FY 2003 Combined Statement. In the December 2026 version 2.1 revision of the benchmark, the maintainers updated the official key for Question 32 to $[90.39, 89.78, 90.91, 91.40]$, aligning it with the revised edition. Question 32 also illustrates output-scale ambiguity because the wording requests values rounded to the hundredths place without stating whether to report decimals ($0.90$) or percentage points ($90.39$), leaving scale selection to depend on implied precision.

\paragraph{Zero-activity rows and printed dashes (Question 44).}
Question 44 asks for the ordinary least-squares slope of the empirical mean-excess function over Defense Federal income and FICA taxes withheld in payroll withholding clearing accounts across Department of Defense subdepartments from FY 1970 to FY 1979, with reference answer $-0.634188$. Several subdepartment rows appear in the historical tables with printed dashes or no current-year activity, so the solver had to decide whether to exclude those rows or include them as zero. Excluding inactive rows and zero-filling them both produce well-formed estimates from the same extracted tables, and our live run selected the wrong convention. In version 2.1 of the benchmark, the maintainers clarified this point directly in the question text by adding the instruction to treat reported rows with no current-year activity as $\$0$.

\paragraph{Missing entries and account scope (Question 72).}
Question 72 asks for the ten-year average of fiscal-year appropriations for fulfilling treaties with the Sioux Indians from 1929 to 1938, with reference answer $\$294,407.50$. Two convention choices interact on this question. First, blank or unprinted cells in individual fiscal years can be omitted from the denominator or counted as zero over the full ten-year window. Second, the solver must decide whether to restrict extraction to the literal heading ``Sioux of different tribes'' or combine related and renamed treaty accounts across the decade. In the live run, the agent computed a candidate matching the reference scope and then replaced it with a broader interpretation.

\paragraph{Cross-heading entity inclusion (Question 75).}
Question 75 asks for the percentage of cumulative Treasury advances through June 30, 1969 for HUD-related housing-credit public-debt borrowing programs, including related FNMA and GNMA housing-finance functions, that was recorded as gross Treasury borrowings from FY 1966 to FY 1969, with reference answer $39.07\%$. In the Treasury statements for those years, relevant FNMA and GNMA borrowing lines appear under separate headings and pages rather than inside the primary HUD table. The live run extracted the underlying numbers and encountered the keyed candidate, but rejected it while adjudicating whether lines printed under a different section heading belonged inside the requested total.

\paragraph{Estimator variants (Question 60).}
Question 60 asks for the log-linear trend growth rate of total audited expenditures for manufacturing postage stamps across the longest consecutive span of war-bond advertisement years, with reference answer $0.025$. Even when the extracted expenditure series is identical, two textbook definitions exist for a log-linear growth rate, namely the fitted log-time regression slope $b$ and the compounded annual rate $\exp(b) - 1$. Both definitions are standard in applied statistics and economics, yet they yield different rounded values at the thousandths place. Version 2.1 of the benchmark also added an explicit decimal output format note for this question, while leaving the estimator choice to standard convention.

\paragraph{{Terminology conflict with the reference formula (Question 29).}}
{Question 29 asks for the ``unnormalized'' year-to-year Bartholomew mobility index over annual expenditure ranks for five Navy Department bureau offices from FY 1850 to FY 1859, with reference answer $0.1333$. Taking the word ``unnormalized'' literally leaves the sum of rank displacements unscaled by the number of observations $n$, whereas the reference answer $0.1333$ divides by $n$. This case illustrates how a single overloaded term in a question can conflict with the normalization convention encoded in the key even when the underlying rank table is extracted without error.}

\section{Audit of Reference Answers in the Public OfficeQA Set}
\label{app:gt-audit}

During iterative harness development on the 133-question public OfficeQA hard development set~\citep{officeqa}, we audited questions where verified source extraction disagreed with the published ground truth (\texttt{published\_gt}). For every item below, we reproduced the published ground truth from primary U.S.\ Treasury Bulletins or external reference tables and documented the exact specification defect, unreflected revision, or unstated convention responsible for the discrepancy. The 30 audited items partition into three mutually exclusive groups{, namely} unambiguous ground-truth and {question-specification} defects (Table~\ref{tab:audit-defects}, 8 items), source-vintage and structural reclassification inconsistencies (Table~\ref{tab:audit-vintage}, 10 items), and underspecified scope, formula, external-source, and output-scale conventions (Table~\ref{tab:audit-conventions}, 12 items). All Treasury Bulletin filenames below omit the common \texttt{treasury\_bulletin\_} prefix and \texttt{.txt} suffix for readability (e.g., \texttt{1982\_03} denotes \texttt{treasury\_bulletin\_1982\_03.txt}).

\begin{table}[htbp]
\centering
\caption{Audited items with unambiguous ground-truth or {question-specification} defects.}
\label{tab:audit-defects}
\footnotesize
\setlength{\tabcolsep}{4pt}
\begin{tabularx}{\textwidth}{l l >{\raggedright\arraybackslash}p{2.7cm} X}
\toprule
UID & Published GT & Issue type & Verification and alternative / corrected value \\
\midrule
\texttt{UID0013} & \texttt{[0.096, -184.143]} & Gross vs.\ net-of-refunds mismatch &
{Question} asks for individual income tax receipts \emph{net of refunds} (FY1929--1942), but GT uses \emph{gross} internal revenue collections from \texttt{1942\_07} (e.g., FY1940: 982M, FY1941: 1,418M vs.\ OMB Historical Table~2.1 net receipts 892M and 1,314M). Net-of-refunds series (FY1934--1942, Treasury FY1929--1933) gives \texttt{[0.091, -175.816]}. \\
\addlinespace[3pt]
\texttt{UID0100} & \texttt{[2.806, 0.030, 8.706]} & Contradictory rounding instructions &
{Question} first specifies rounding the YoY growth rate percent to the nearest hundredth (\texttt{2.81}), then states all numbers must be rounded to the nearest thousandth (\texttt{2.806}). \\
\addlinespace[3pt]
\texttt{UID0110} & \texttt{[2017, 0.69]} & Incorrect geometric mean formula &
GT does not convert quarterly percent growth rates into growth factors $1 + r/100$ before taking the fourth root. For 2017 quarterly rates (2.3, 2.2, 3.2, 3.5), the true geometric mean is \texttt{2.80\%}, not \texttt{0.69}. \\
\addlinespace[3pt]
\texttt{UID0113} & {\texttt{17.69}} & Missing sign in answer &
Since the 1981 savings note redemption rate is lower than 1980, the signed relative difference in percentage points must be negative (\texttt{-17.69}), whereas the answer omitted the minus sign (\texttt{17.69}). \\
\addlinespace[3pt]
\texttt{UID0120} & \texttt{[44.00,231.52]} & GT formatting / parser defect &
Missing space after the comma delimiter causes \texttt{reward.py} (which strips thousands-separator commas before number extraction) to misparse the bracketed pair as a single malformed number instead of \texttt{[44.00, 231.52]}. \\
\addlinespace[3pt]
\texttt{UID0154} & \texttt{12} & Incorrect count &
Counting calendar months in Feb 1977--Jan 1979 with marketable Treasury bills exceeding \$20,000M in the cited table (March 1977, p.\ 75, TSO-3) yields \texttt{7}, not \texttt{12}. \\
\addlinespace[3pt]
\texttt{UID0216} & \texttt{0.6841} & {Question}/source period mismatch &
{Question} specifies \emph{calendar years} 1941--1943, but GT uses complete \emph{fiscal-year} columns from \texttt{1941\_10} (7607/6080), \texttt{1942\_10} (12799/26011), and \texttt{1943\_10} (22282/72109), giving \texttt{0.6841}. Calendar-year Jan--Dec totals give \texttt{0.4825}. \\
\addlinespace[3pt]
\texttt{UID0237} & \texttt{0.03} & Unit/definition contradiction &
GT computes the dimensionless midpoint-normalized ratio (\texttt{0.0298} $\to$ \texttt{0.03}) from \texttt{2007\_09} OFS-1 (June 2007: 4,156,876M; June 2006: 4,034,853M), while the {question} requests the answer ``reported in billions of nominal dollars'' (raw difference $\approx$ \texttt{122.02}B). \\
\bottomrule
\end{tabularx}
\end{table}

\begin{table}[htbp]
\centering
\caption{Audited items with source-vintage or structural reclassification inconsistencies.}
\label{tab:audit-vintage}
\footnotesize
\setlength{\tabcolsep}{4pt}
\begin{tabularx}{\textwidth}{l l >{\raggedright\arraybackslash}p{2.7cm} X}
\toprule
UID & Published GT & Issue type & Verification and alternative / corrected value \\
\midrule
\texttt{UID0039} & \texttt{180681} & Structural reclassification (FEMA/DHS) &
GT uses \texttt{2004\_03} FFO-3, where Jan 2003 FEMA is \texttt{'-'} and noted as folded into DHS, yielding \texttt{180681} while potentially retaining FEMA activity inside DHS despite explicit FEMA exclusion. Using \texttt{2003\_12}, where FEMA is listed separately (483) and excluded directly, gives \texttt{180696}. \\
\addlinespace[3pt]
\texttt{UID0049} & \texttt{1.56} & Structural reclassification (comparability) &
GT takes FY1941 National Defense = 6,301 from \texttt{1942\_02} (1943 Budget basis, giving \texttt{1.56}), whereas FY1933--1940 use Daily Treasury Statement (DTS) classifications. Using the comparable DTS FY1941 value 6,080 from \texttt{1941\_10} (already including Maritime Commission urgent ship construction) gives \texttt{1.54}. \\
\addlinespace[3pt]
\texttt{UID0065} & \texttt{1.8\%} & Unrevised first-publication data &
GT uses initial bulletins \texttt{1995\_12} (Q3 1995: 2.0\%) and \texttt{1998\_06} (Q1 1998: 0.2\%) $\to$ \texttt{1.8\%}. Revised values in \texttt{1996\_03} (1.4\%) and \texttt{1998\_12} (3.5\%) give \texttt{2.1\%}. \\
\addlinespace[3pt]
\texttt{UID0073} & \texttt{6379.29} & Unrevised FFO-5 data &
GT uses \texttt{1982\_03} FFO-5 (Jul 1981: 58,486; Sep 1981: 53,698) $\to$ \texttt{6379.29}. Later \texttt{r}-flagged revisions in \texttt{1982\_09} (58,172) and \texttt{1982\_11} (53,964) give \texttt{6363.53}. \\
\addlinespace[3pt]
\texttt{UID0101} & \texttt{[-0.153, 0.847, -1.162]} & Unrevised vintage \& arc-elasticity definition &
GT uses first-published FY2011 DOL outlays 135,030 (\texttt{2011\_12}) rather than revised 131,973 (\texttt{2012\_12}). Additionally, the third entry computes midpoint \% change in outlays only (\texttt{-1.162}) rather than dividing by the midpoint \% change in years. \\
\addlinespace[3pt]
\texttt{UID0124} & \texttt{[7.1, 82]} & Unrevised SBN data &
GT uses \texttt{2005\_06} March 2005 redemptions (all-series 1,171; Series~I 86) with March 2000 (1,657; 4) $\to$ \texttt{[7.1, 82]}. Revised March 2005 figures in \texttt{2005\_09} and \texttt{2006\_03} (1,179; 94) give \texttt{[7.7, 90]}. \\
\addlinespace[3pt]
\texttt{UID0140} & \texttt{907,654} & Unrevised FFO-1 data (\& CY/FY wording) &
{Question} says calendar years while FFO-1 reports fiscal years; GT uses older \texttt{2004\_06} FFO-1 values (FY2000--2003: 236,917; 127,401; $-157{,}823$; $-374{,}791$) instead of revised \texttt{2005\_06} values (236,619; 128,281; $-157{,}804$; $-377{,}140$). \\
\addlinespace[3pt]
\texttt{UID0155} & \texttt{29347.01} & Unrevised IFS-1 data &
GT uses \texttt{2011\_09} July 2011 IFS-1 reserve assets (11,041; 57,182; 54,635; 23,024) $\to$ \texttt{29347.01}. Revised \texttt{2012\_09} updates the fourth entry to 26,845, giving \texttt{29629.99}. \\
\addlinespace[3pt]
\texttt{UID0179} & \texttt{0.3719} & Unrevised FCP data &
GT uses \texttt{1977\_05} Sep 1976 FCP values (Belgian franc 13,327; Canadian dollar 10,806) $\to r = \texttt{0.3719}$. Revised \texttt{1977\_08} values (10,360; 10,683) give $r = \texttt{0.3625}$. \\
\addlinespace[3pt]
\texttt{UID0238} & \texttt{80686} & Snapshot vintage ambiguity &
GT uses the in-year Feb 26, 1982 PDO-1 snapshot (\texttt{1982\_03}: \texttt{80686}), which excludes securities already matured in Jan--Feb 1982. The complete-year pre-1982 snapshot (Dec 31, 1981 in \texttt{1982\_01}) gives \texttt{95068}. \\
\bottomrule
\end{tabularx}
\end{table}

\begin{table}[htbp]
\centering
\caption{Audited items with underspecified scope, formula, external-source, or output-scale conventions.}
\label{tab:audit-conventions}
\footnotesize
\setlength{\tabcolsep}{4pt}
\begin{tabularx}{\textwidth}{l l >{\raggedright\arraybackslash}p{2.7cm} X}
\toprule
UID & Published GT & Issue type & Verification and alternative / corrected value \\
\midrule
\texttt{UID0069} & \texttt{-18.51\%} & Output scale (percent vs.\ decimal) &
Both GT and agent identify the same worst historical simple return ($-0.185099$). {Question} omits whether expected shortfall should be reported as a percentage (\texttt{-18.51\%}) or decimal (\texttt{-0.19}). \\
\addlinespace[3pt]
\texttt{UID0096} & \texttt{0.388} & Output scale (decimal vs.\ percent) &
Both obtain the same FY1939--1941 average dutiable customs duty rate (38.757496\%). {Question} omits whether to output a decimal ratio (\texttt{0.388}) or percentage (\texttt{38.757}). \\
\addlinespace[3pt]
\texttt{UID0102} & \texttt{57.50} & Intermediate-value rounding order &
{Question} does not define ``intermediate values.'' GT rounds source monthly receipts to tenths of billions before computing Type-7 quartiles, whereas rounding derived $Q_1$ and $Q_3$ to tenths yields a different H-spread. \\
\addlinespace[3pt]
\texttt{UID0130} & \texttt{925132} & Table-family scope &
GT uses TSO-1 Total Federal Securities (Feb 1980: 861,602; Feb 1981: 956,897 $\to$ \texttt{925132}). The same bulletins contain OFS-1/FD-1 month-end totals (861,603; 956,898), giving \texttt{925133}. \\
\addlinespace[3pt]
\texttt{UID0150} & \texttt{[191.85, -18.39]} & Operation order (FX vs.\ smoothing) &
GT applies exponential smoothing ($\alpha=0.3$) to USD bond prices and converts the 1976 forecast to DEM at the end, rather than converting each annual USD price (1972--1975) to DEM before smoothing. \\
\addlinespace[3pt]
\texttt{UID0172} & \texttt{372507.20} & External FX source / rounding &
Bank of England June 30, 2002 USD/GBP is 0.6554 (rounds to 0.66), whereas GT multiplies 573,088M USD by 0.65 (\texttt{372507.20}) from an unspecified FX source. \\
\addlinespace[3pt]
\texttt{UID0188} & \texttt{2051.51} & External price source / wording &
GT uses a rounded annual 1948 silver price ($\approx 0.74$/oz $\to$ \texttt{2051.51}); MeasuringWorth's gold/silver ratio with \$35/oz gold gives 0.7436/oz (\texttt{2061.42}). {Question} also pairs ``real inflation adjusted'' price with ``computed nominal values.'' \\
\addlinespace[3pt]
\texttt{UID0201} & \texttt{[0.012, surplus]} & Estimator variant (2-value Gini) &
Standard population Gini $|x_1 - x_2| / (2(x_1 + x_2))$ differs by a factor of two from the small-sample normalized form $|x_1 - x_2| / (x_1 + x_2)$ matching GT on receipts 753 and expenditures 735. \\
\addlinespace[3pt]
\texttt{UID0204} & \texttt{0.17} & Narrative vs.\ table precision &
GT pads the Sep 2011 narrative approximation (\$1.3T) to 1.30 ($|1.47 - 1.30| = \texttt{0.17}$). Table FFO-1 reports \$1,294,236M (\$1.29T rounded to hundredths), giving \texttt{0.18}. \\
\addlinespace[3pt]
\texttt{UID0227} & \texttt{261} & Table / entity scope &
{Question} asks for ``sales and redemptions outstanding'' without specifying Savings Notes. GT uses standalone Savings Notes SN-1 (\texttt{261}), whereas SB-2 (Savings Bonds, 67,132--67,274) and combined SBN-2 (67,393--67,536) differ by two orders of magnitude. \\
\addlinespace[3pt]
\texttt{UID0244} & \texttt{504.12} & External FX precision &
Applying Dec 1959 USD/CAD to 530M USD: GT uses 8-decimal StatCan (0.95116477 $\to$ \texttt{504.12}), whereas FRED/OECD (0.951) gives \texttt{504.03} and the printed Bank of Canada PDF (0.9512) gives \texttt{504.14}. \\
\addlinespace[3pt]
\texttt{UID0245} & \texttt{-0.113} & Formula variant (Fisher Ideal vs.\ midpoint) &
{Question} asks for ``Fisher Ideal symmetric growth rate'' on yields 13.61 (Aug 1981) and 12.15 (Aug 1982). GT uses the arithmetic midpoint denominator ($-0.113354 \to \texttt{-0.113}$), whereas a geometric-mean denominator gives $-0.113537 \to \texttt{-0.114}$. \\
\bottomrule
\end{tabularx}
\end{table}

\end{document}